\documentclass[10pt,twocolumn,letterpaper]{article}

\usepackage{cvpr}              
\definecolor{cvprblue}{rgb}{0.21,0.49,0.74}
\usepackage[pagebackref,breaklinks,colorlinks,allcolors=cvprblue]{hyperref}

\def\confName{CVPR}
\def\confYear{2027}

\title{FedTASC: Global VLM Calibration and Tail-Aware Sampling for One-Shot Federated Active Learning}

\author{Lei Cui, Lixiang Lian\thanks{Corresponding Author.} \\
ShanghaiTech University\\
{\tt\small {cuilei2025,lianlx@shanghaitech.edu.cn}}}

\begin{document}
\maketitle
\begin{abstract}
Federated active learning (FAL) reduces annotation costs by selecting informative samples without sharing raw client data. However, sample selection becomes difficult when global long-tailed distributions and local client heterogeneity coexist, particularly in one-shot cold-start settings where no initial labels or trained task classifiers are available to guide selection. We propose FedTASC, \textbf{Fed}erated \textbf{T}ail-\textbf{A}ware \textbf{S}ampling with \textbf{C}alibration, a VLM-assisted one-shot FAL framework. Specifically, FedTASC leverages a frozen vision-language model (VLM) to generate initial predictions and aggregates class-wise confidence statistics across clients to mitigate VLM prediction biases through global calibration. Based on the calibrated predictions, FedTASC estimates the global class distribution and jointly exploits global class rarity and local client specialization to allocate annotation budgets, 
prioritizing  globally rare but locally concentrated classes. Representative samples are then selected  within each pseudo-labeled class for one-shot annotation. Experiments across four datasets demonstrate that FedTASC improves tail-class accuracy by up to 17.26 percentage points while maintaining strong overall performance. Ablation studies further validate the benefits of global VLM calibration and tail-aware sampling in improving pseudo-label reliability, distribution estimation, and classification performance.
\end{abstract}
    
\section{Introduction}
\label{sec:intro}
Federated active learning (FAL) enables decentralized clients to collaboratively select informative samples for annotation, aiming to maximize model performance under limited labeling budgets while preserving data privacy \cite{ahmed2020federatedal,ahn2024fal,wu2022federatedal,cao2023kafal,kim2023logo}. 
However, real-world FAL faces  challenges arising from the coexistence of global long-tailed class distributions and local client heterogeneity \cite{aggarwal2020imbalanced,choi2021vabal,bengar2022classbalanced,zong2026fairfal}.
Specifically, the aggregated data across clients may exhibit severe class imbalance, with abundant samples from a few head classes but limited samples from many tail classes.
Meanwhile, heterogeneous (non-IID) data distributions lead to varying class compositions and proportions across clients. 
The interplay between these two characteristics further complicates sample selection, as globally rare classes may be concentrated on only a few clients and easily overlooked in favor of dominant classes, leading to biased model training and degraded performance on tail classes.
However, most existing FAL approaches primarily address client heterogeneity under globally balanced class distributions \cite{ahn2024fal,chen2024fedevidential,cao2023kafal,kim2023logo,zong2025ifal},  while recent long-tailed FAL methods still rely on labeled data and trained task models to guide sample selection \cite{zong2026fairfal}.

Another challenge in FAL arises at the cold-start stage, where informative samples must be selected for annotation without initial labeled data or trained task-specific models. Unlike conventional FAL approaches that rely on iterative model-guided selection  \cite{ahn2024fal,chen2024fedevidential,cao2023kafal,kim2023logo,zong2025ifal}, one-shot FAL aims to select a single batch of samples for annotation to initialize subsequent federated learning (FL) \cite{yang2019singleshot,viering2019nuclear,jin2022oneshot,shoham2023experimental,huang2024lewis}.
Pretrained vision-language models (VLMs) offer a promising solution by transferring rich visual-semantic knowledge to downstream tasks through zero-shot image-text alignment \cite{radford2021clip,jia2021align,vasu2024mobileclip}. Specifically, VLMs can generate pseudo-labels and prediction scores for unlabeled samples without task-specific training, providing a semantic basis for estimating class distributions and guiding sample selection. Nevertheless, effectively exploiting such pretrained knowledge in one-shot FAL remains challenging, particularly when global long-tailed distributions and local client heterogeneity coexist.

Despite their remarkable zero-shot capabilities, pretrained VLMs often exhibit class-dependent prediction biases and unreliable confidence estimates when applied to domain-specific datasets. Such biases arise from imbalanced pretrained knowledge and poorly calibrated confidence scores, potentially leading to incorrect yet overconfident predictions \cite{radford2021clip,safaei2025vlmal}.
These limitations are further exacerbated by the coexistence of global long-tailed distributions and local client heterogeneity. 
In particular, locally skewed data may be insufficient for reliable client-specific calibration, 
while the biased pseudo-labels can distort the global class distribution estimates and cause rare classes to be overlooked during selection. Therefore, effective one-shot FAL requires globally informed VLM prediction calibration to improve the reliability of pseudo-labels, together with tail-aware sample selection that jointly considers global class scarcity and local data characteristics.

To address these challenges, we propose FedTASC, a VLM-assisted one-shot FAL framework for cold-start learning under global long-tailed distributions and local client heterogeneity. FedTASC leverages a frozen VLM to extract visual features and generate pseudo-labels for unlabeled samples. 
To mitigate class-dependent prediction biases, we develop a global context-guided calibration mechanism that aggregates 
lightweight class-wise confidence statistics across clients to calibrate local VLM predictions. 
Based on the calibrated predictions, FedTASC estimates the global class distribution and develops a tail-aware sampling strategy that jointly exploits global class rarity and local specialization to allocate annotation budgets. Representative samples are then selected within each pseudo-labeled class for a single round of annotation, followed by federated model training.

The contributions are summarized as follows:
\begin{itemize}
    \item \textbf{One-shot FAL under long-tailed and heterogeneous distributions.} We investigate the challenging problem of cold-start FAL, where a single round of sample annotation must be performed without labeled data or a trained task-specific model. Unlike conventional FAL methods, our framework jointly addresses global long-tailed class distributions and local client heterogeneity by leveraging pretrained VLM knowledge for collaborative sample selection.

    \item \textbf{Global context-guided VLM calibration.} We develop a label-free calibration mechanism that aggregates class-wise high-confidence predictions across distributed clients to establish global confidence references. These references are used to mitigate class-dependent prediction biases in local VLM outputs, providing a more reliable basis for pseudo-label generation and global class distribution estimation without sharing raw data.

    \item \textbf{Tail-aware federated sampling.} We propose a tail-aware budget allocation strategy that jointly exploits global class rarity and local class specialization, prioritizing globally underrepresented classes that are relatively concentrated at individual clients. Combined with feature-space representative sampling, this enables coordinated one-shot annotation to improve the representation of tail classes during subsequent federated training.

    \item \textbf{Experimental validation.} We conduct extensive experiments under varying degrees of global class imbalance and client heterogeneity to evaluate the effectiveness and robustness of FedTASC. Ablation studies validate the benefits of global context-guided VLM calibration in improving pseudo-label reliability and class distribution estimation, as well as the effectiveness of tail-aware budget allocation in enhancing tail-class representation. The results demonstrate the advantages of FedTASC over existing baselines for one-shot FAL, particularly under long-tailed and heterogeneous data distributions.
    \end{itemize}

\section{Related Work}
\label{sec:related}

\subsection{Federated Active Learning}

Active learning (AL) methods generally follow uncertainty-based, diversity-based, or hybrid acquisition paradigms
\cite{ren2021survey,gal2017deep,kirsch2019batchbald}.
Uncertainty-based methods prioritize samples with uncertain predictions
\cite{gal2017deep,beluch2018ensemble,yoo2019learningloss,kirsch2019batchbald}, 
whereas diversity-based methods improve feature-space coverage through clustering, coreset construction, submodular selection, or distribution coverage \cite{arthur2007kmeanspp,sener2018coreset,wei2015submodularity, yehuda2022probcover,wang2022usl,xie2023activeft}.
Hybrid and information-based methods jointly consider informativeness and representativeness \cite{shui2020deep,ash2021bait}.
FAL extends active acquisition to decentralized data while keeping raw client data local. Existing methods combine local and global models, prediction discrepancies, clustering, and hybrid acquisition scores to handle client heterogeneity \cite{cao2023kafal,kim2023logo,zong2025ifal,zong2026fairfal}.
However, these FAL methods require trained query models, part of labeled data or repeated acquisition rounds. 

\subsection{One-Shot Cold-Start Active Learning}

One-shot AL selects the entire query set
before acquiring annotations, while cold-start AL further
assumes no initial labeled data or trained task models. In centralized settings, early studies explored one-shot
selection using pseudo-annotators \cite{yang2019singleshot},
while recent methods leverage pretrained or self-supervised
representations for cold-start selection
\cite{yuan2020coldstart,wang2022usl,yehuda2022probcover,
xie2023activeft,huang2024lewis}.
However, these methods do not explicitly address federated
data heterogeneity. Most existing FAL approaches instead
rely on iterative, model-guided acquisition
\cite{cao2023kafal,kim2023logo,zong2025ifal}.
Recent alternatives include FAST \cite{li2025fast}, which
combines foundation model-assisted weak labeling with
labeled seed data, and FALE \cite{tang2025fale}, which
enables label-free, one-shot selection for federated
regression through leverage score sampling. 
Pretrained VLMs offer promising zero-shot pseudo-labels
for cold-start selection, but their class-dependent
prediction biases can compromise selection reliability
\cite{radford2021clip,safaei2025vlmal}.
These limitations motivate globally informed sample
selection for one-shot cold-start federated classification.

\subsection{Long-Tailed Active Learning}

Long-tailed learning addresses class imbalance through
resampling, loss reweighting, representation learning,
classifier decoupling, and logit adjustment
\cite{zhang2023longtailed,kang2020decoupling,menon2021logit}.
In FL, CReFF \cite{shang2022creff}, FedLoGe
\cite{xiao2024fedloge}, and RUCR \cite{huang2024rucr}
address long-tailed distributions through classifier
refinement and representation learning, rather than active sample selection. 
For long-tailed AL, ALOR \cite{wang2025alor} employs
VLM-assisted tail-first sampling in centralized settings.  In FAL, FairFAL \cite{zong2026fairfal}
promotes class-balanced acquisition under global imbalance
and client heterogeneity, but relies on trained query models
and iterative selection. SCOPE \cite{hossen2026scope}
leverages frozen VLMs and global class statistics for
long-tailed federated coreset selection from labeled data.
In contrast, FedTASC addresses one-shot cold-start FAL
over fully unlabeled, long-tailed, and heterogeneous
client data through global VLM calibration and
tail-aware sampling.
\begin{figure*}[t]
    \centering
    \includegraphics[width=\textwidth]{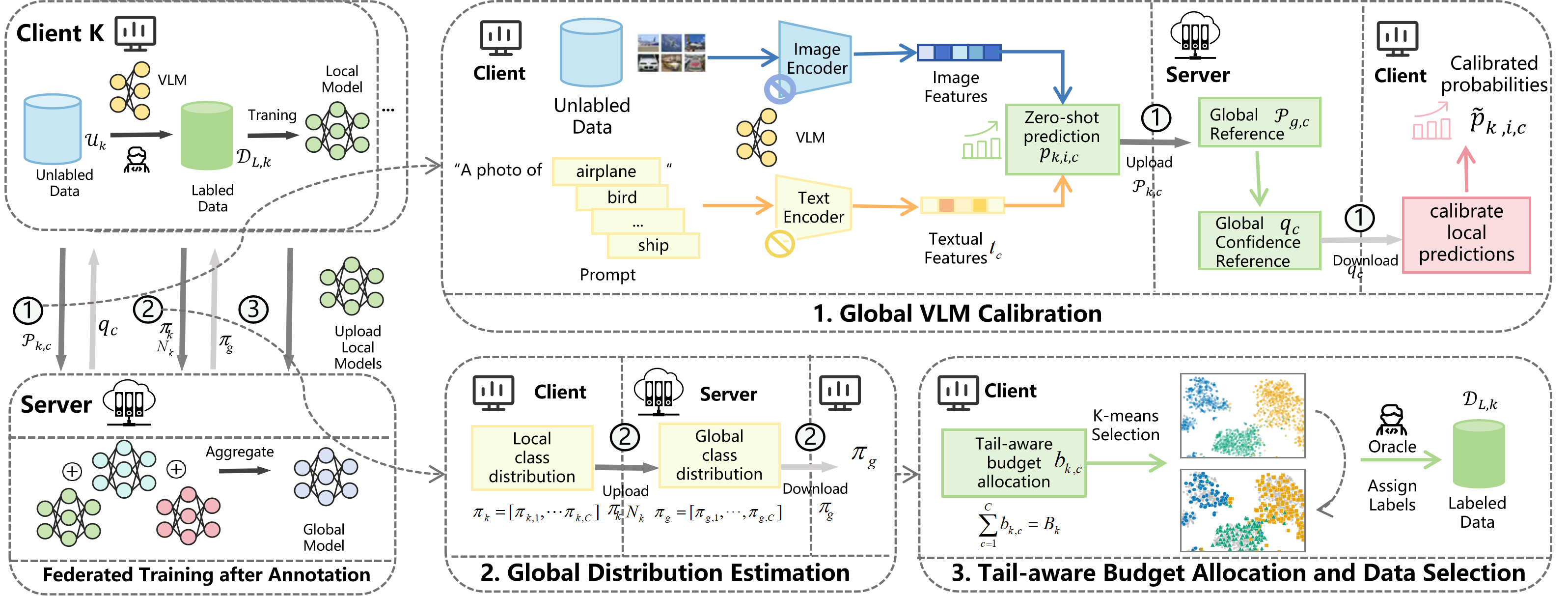}
    \caption{Overview of the proposed FedTASC framework. A frozen VLM extracts image and text features and generates class predictions for local unlabeled data.  Lightweight class-wise statistics are aggregated to calibrate VLM predictions and estimate the global pseudo-label distribution. FedTASC then allocates class-wise annotation budgets based on global class rarity and local class specialization, and applies K-means within each pseudo-labeled group to select representative samples. The selected samples are annotated once and used for subsequent federated training.}
    \label{fig:framework}
\end{figure*}

\section{Preliminaries}
\label{sec:preliminaries}

\subsection{One-Shot Federated Active Learning}
We consider one-shot FAL at the cold-start stage.
The federated system consists
of $K$ clients, each holding an unlabeled dataset
$\mathcal{U}_k=\{x_{k,i}\}_{i=1}^{N_k}$ with
$N_k=|\mathcal{U}_k|$. The global unlabeled dataset is
$\mathcal{U}=\bigcup_{k=1}^K\mathcal{U}_k$.
Given a local annotation budget $B_k$, each client selects
a query set $\mathcal{Q}_k$ satisfying
\begin{equation}
\mathcal{Q}_k\subseteq\mathcal{U}_k,\quad
|\mathcal{Q}_k|=B_k.
\label{eq:local_query_set}
\end{equation}
After annotation, the resulting
labeled datasets $\{\mathcal{D}_{L,k}\}_{k=1}^K$ are used
to train a federated task model.

\subsection{Long-Tailed and Heterogeneous Data}
We consider the coexistence of global long-tailed class
distributions and local client heterogeneity. 
Let
$\mathcal{C}$ denote the set of $C$ classes, and define
\begin{equation}
N_{k,c}=\sum_{i=1}^{N_k}\mathbb{I}(y_{k,i}=c),
\quad
N_c=\sum_{k=1}^{K}N_{k,c},
\end{equation}
where $y_{k,i}\in\mathcal{C}$ is the ground-truth label
of sample $x_{k,i}$, unknown during sample selection.
Global long-tail imbalance is characterized by
$N_{c_{\mathrm{tail}}}\ll N_{c_{\mathrm{head}}}$,
where $c_{\mathrm{tail}}$ and $c_{\mathrm{head}}$
denote tail and head classes, respectively.
Client heterogeneity is modeled through a class-wise
Dirichlet partition,
\begin{equation}
\boldsymbol{\theta}_c
\sim \mathrm{Dir}(\alpha\mathbf{1}_K),
\end{equation}
where $\boldsymbol{\theta}_c$ specifies the allocation
proportions of class $c$ across clients, and smaller
$\alpha$ induces stronger heterogeneity \cite{wang2025alor}.

\subsection{VLM-Based Pseudo-Labeling}
To enable sample selection without labeled data, we
employ a frozen VLM with an image
encoder $f(\cdot)$ and a text encoder $g(\cdot)$.
For each class $c$, a text prompt $t_c$ is constructed
using its class name. The zero-shot prediction score
of sample $x_{k,i}$ for class $c$ is given by
\begin{equation}
\label{eq:vlm_prediction_probabilities}
p_{k,i,c} =
\frac{\exp(s_{k,i,c}/\tau)}
{\sum_{c'=1}^{C}\exp(s_{k,i,c'}/\tau)},
\end{equation}
where
$s_{k,i,c}=\mathrm{sim}(f(x_{k,i}),g(t_c))$
denotes the cosine similarity, and $\tau$ is the
softmax temperature. The initial pseudo-label is
$\hat y_{k,i}=\arg\max_{c\in\mathcal{C}}p_{k,i,c}$.
However, these predictions may exhibit class-dependent
biases, motivating the global VLM calibration introduced
in the next section.

\section{Methodology}
We propose \textbf{FedTASC}, a \textbf{Fed}erated \textbf{T}ail-\textbf{A}ware \textbf{S}ampling with \textbf{C}alibration framework for one-shot cold-start acquisition. As illustrated in \cref{fig:framework}, FedTASC aggregates lightweight class-level statistics across clients to calibrate VLM predictions and estimate the global pseudo-label distribution. Each client uses global class rarity and local class specialization to allocate its annotation budget across pseudo-labeled classes, followed by K-means clustering to select representative samples. 
All samples are selected without ground-truth labels and  subsequently annotated for federated model training. 
\subsection{Global VLM Calibration}
\label{sec:contextual_calibration}

Pretrained VLMs exhibit  class-dependent prediction
biases due to imbalanced pretraining knowledge, leading
to unreliable pseudo-labels. To mitigate such biases,
we construct a global confidence reference from
class-wise high-confidence predictions across clients
to calibrate local VLM outputs.
For each class $c$, client $k$ retains the top-$M$
prediction scores from its unlabeled pool:
\begin{equation}
\mathcal{P}_{k,c}
=
\operatorname{Top}_{M}
\left(
\{p_{k,i,c}\}_{i=1}^{N_k}
\right),
\label{eq:local_topm_responses}
\end{equation}
where $\operatorname{Top}_{M}(\cdot)$ returns the $M$ largest probability values,
$p_{k,i,c}$ is the VLM prediction score
defined in \cref{eq:vlm_prediction_probabilities}.
Each client uploads only these class-wise scores
to the server, which constructs the global reference as
\begin{equation}
\mathcal{P}_{g,c}
=
\operatorname{Top}_{M}
\left(
\bigcup_{k=1}^{K}\mathcal{P}_{k,c}
\right),
\label{eq:global_topm_responses}
\end{equation}
\begin{equation}
q_c
=
\frac{1}{M}
\sum_{m=1}^{M}p_{g,c}^{(m)},
\qquad
p_{g,c}^{(m)}\in\mathcal{P}_{g,c},
\label{eq:contextual_prior}
\end{equation}
where
$q_c$ represents the global confidence reference
for class $c$.

The server broadcasts $\{q_c\}_{c=1}^{C}$ to all clients, which calibrate their local predictions as
\begin{equation}
\widetilde{p}_{k,i,c}
=
\frac{p_{k,i,c}/(q_c+\epsilon)}
{\sum_{d=1}^{C}p_{k,i,d}/(q_d+\epsilon)},
\label{eq:contextual_calibration}
\end{equation}
where $\epsilon>0$ ensures numerical stability.
This calibration reweights and normalizes the original predictions according to their global confidence references, mitigating systematic differences in VLM responses across classes. 

\subsection{Global Distribution Estimation}
\label{sec:distribution_estimation}
Based on the calibrated VLM predictions, each client
estimates its local class distribution through
pseudo-labeling. Specifically, the calibrated pseudo-label
of sample $x_{k,i}$ is given by
\begin{equation}
\widetilde{y}_{k,i}
=\arg\max_{c\in\mathcal C}\widetilde{p}_{k,i,c}.
\label{eq:semantic_pseudo_label}
\end{equation}
The samples assigned to class $c$ at client $k$ form
the pseudo-labeled group
\begin{equation}
\mathcal{G}_{k,c}
=\{x_{k,i}\in\mathcal{U}_k
\mid\widetilde{y}_{k,i}=c\},
\quad
m_{k,c}=|\mathcal{G}_{k,c}|.
\label{eq:pseudo_labeled_group}
\end{equation}
The estimated local class proportion is
$\pi_{k,c}=m_{k,c}/N_k$.

Each client uploads its local class proportions
$\boldsymbol{\pi}_k=[\pi_{k,1},\ldots,\pi_{k,C}]$
and dataset size $N_k$ to the server. The global
pseudo-label distribution is estimated through
weighted aggregation:
\begin{equation}
\pi_{g,c}
=\sum_{k=1}^{K}\frac{N_k}{N}\pi_{k,c}
=\frac{1}{N}\sum_{k=1}^{K}m_{k,c},
\quad N=\sum_{k=1}^{K}N_k.
\label{eq:global_pseudo_label_proportion}
\end{equation}
The server then broadcasts
$\boldsymbol{\pi}_g=[\pi_{g,1},\ldots,\pi_{g,C}]$
to all clients, providing global class distribution
information for subsequent tail-aware budget allocation.

\subsection{Tail-Aware Budget Allocation}
\label{sec:tail_budget}

To prioritize globally underrepresented classes, FedTASC allocates the annotation budget by jointly considering \textbf{global class rarity} and \textbf{local class specialization}. Specifically, the global class rarity of class $c$ is defined as
\begin{equation}
R_c
=
\frac{1}{\pi_{g,c}+\epsilon},
\label{eq:global_rarity}
\end{equation}
which assigns higher priority to globally rare classes.
The local class specialization of class $c$ at client $k$ is defined as
\begin{equation}
L_{k,c}
=
\frac{\pi_{k,c}+\epsilon}
{\pi_{g,c}+\epsilon},
\label{eq:local_specialization}
\end{equation}
which characterizes the relative concentration of
class $c$ at client $k$ compared with its global proportion.

Combining these two factors, we define a tail-aware
priority score
\begin{equation}
T_{k,c}
=
R_c^{\gamma}L_{k,c}^{\beta},
\label{eq:tail_score}
\end{equation}
where $\gamma$ and $\beta$ control the contributions
of global rarity and local specialization, respectively.
This design prioritizes classes that are globally scarce
but relatively abundant at individual clients.
Given the local annotation budget $B_k$, the
normalized allocation weight is
\begin{equation}
\omega_{k,c} =
\frac{T_{k,c}}
{\sum_{d\in\mathcal{C}_k}T_{k,d}},
\quad c\in\mathcal{C}_k,
\label{eq:quota_weight}
\end{equation}
where $\mathcal{C}_k=\{c:m_{k,c}>0\}$ denotes the
locally available pseudo-labeled classes.
For $c\notin\mathcal{C}_k$, we set $\omega_{k,c}=0$.

The resulting quotas $B_k\omega_{k,c}$ are converted
into integer class budgets $b_{k,c}$ subject to
\begin{equation}
b_{k,c}\in\mathbb{Z}_{\geq0},\quad
b_{k,c}\leq m_{k,c},\quad
\sum_{c=1}^{C}b_{k,c}=B_k.
\label{eq:budget_constraints}
\end{equation}

\subsection{Class-Wise K-Means Selection}
\label{sec:class_wise_kmeans}
Given the allocated class budgets, each client performs
K-means clustering within each pseudo-labeled group
$\mathcal{G}_{k,c}$ using normalized VLM image features.
Specifically, for each class with $b_{k,c}>0$,
$\mathcal{G}_{k,c}$ is partitioned into $b_{k,c}$ clusters,
and the sample nearest to each cluster centroid is selected:
\begin{equation}
x_{k,c,r}^{*}
=
\arg\min_{x_{k,i}\in\mathcal{A}_{k,c,r}}
\left\|
\mathbf{z}_{k,i}-\boldsymbol{\mu}_{k,c,r}
\right\|_2^2,
\label{eq:nearest_centroid_selection}
\end{equation}
where $\mathbf{z}_{k,i}$ denotes the normalized VLM image
feature, $\mathcal{A}_{k,c,r}$ and
$\boldsymbol{\mu}_{k,c,r}$ denote the $r$-th cluster
and its centroid, respectively, for
$r=1,\ldots,b_{k,c}$.
The final query set of client $k$ is
\begin{equation}
\mathcal{Q}_k
=
\bigcup_{c=1}^{C}
\{x_{k,c,r}^{*}\}_{r=1}^{b_{k,c}},
\quad
|\mathcal{Q}_k|
=
\sum_{c=1}^{C}b_{k,c}=B_k.
\label{eq:client_query_set}
\end{equation}
Thus, tail-aware budget allocation prioritizes
underrepresented classes, while class-wise K-means
selection promotes sample diversity within each class.

\subsection{One-Shot Annotation and Federated Training}
\label{sec:annotation_training}

After all client query sets are finalized, an annotation oracle assigns labels to the selected samples. The resulting labeled dataset on client $k$ is
\begin{equation}
\mathcal{D}_{L,k}
=
\{(x_{k,i},y_{k,i})\mid x_{k,i}\in\mathcal{Q}_k\},
\label{eq:annotated_set}
\end{equation}
where ground-truth labels are acquired only after sample
selection. 
The annotated samples are subsequently used to train an independently initialized task-specific classifier $f_{\theta}$ with FedAvg \cite{mcmahan2017fedavg} without further acquisition rounds. 
The overall procedure is summarized in \cref{alg:fedtasc}.

\begin{algorithm}[t]
\caption{FedTASC Framework}
\label{alg:fedtasc}
\begin{algorithmic}[1]
\Require Unlabeled client pools $\{\mathcal{U}_k\}_{k=1}^{K}$, frozen VLM, annotation budgets $\{B_k\}_{k=1}^{K}$
\Ensure Query sets $\{\mathcal{Q}_k\}_{k=1}^{K}$, trained federated model

\State \textbf{Stage 1: Global VLM Calibration}
\For{each client $k$}
\State Compute VLM prediction scores $p_{k,i,c}$
\State Upload class-wise top-$M$ scores $\{\mathcal{P}_{k,c}\}_{c=1}^{C}$
\EndFor
\State Server constructs and broadcasts  global
confidence references $\{q_c\}_{c=1}^{C}$

\State \textbf{Stage 2: Global Distribution Estimation}
\For{each client $k$}
\State Calibrate predictions $\widetilde{p}_{k,i,c}$
    using Eq.~\eqref{eq:contextual_calibration}
\State Generate pseudo-labels $\widetilde{y}_{k,i}$
    and groups $\mathcal{G}_{k,c}$
\State Upload $\boldsymbol{\pi}_k$ and $N_k$
\EndFor
\State Server aggregates and broadcasts the global pseudo-label distribution $\boldsymbol{\pi}_g$

\State \textbf{Stage 3: Tail-Aware Sample Selection}
\For{each client $k$}
\State Compute global class rarity $R_c$ and local class specialization $L_{k,c}$
\State Assign class budgets $b_{k,c}$ to 
$\mathcal{G}_{k,c}$
\State Select representative samples via class-wise
    K-means to form $\mathcal{Q}_k$
\EndFor

\State \textbf{Stage 4: Annotation and Federated Training}
\State Annotate $\{\mathcal{Q}_k\}_{k=1}^{K}$ once using an oracle
\State Train the federated model using FedAvg
\State \Return $\{\mathcal{Q}_k\}_{k=1}^{K}$ and the trained federated model
\end{algorithmic}
\end{algorithm}

\section{Experiments}
\label{sec:experiments}

\subsection{Experimental Setup}
\label{sec:experimental_setup}

\noindent\textbf{Datasets and federated partition.}
We evaluate FedTASC on four datasets: CIFAR-10, CIFAR-100, FMNIST, Tiny-ImageNet-200
\cite{krizhevsky2009learning,xiao2017fashion,tinyimagenet2015}.
By default, we construct a long-tailed training set with a target Imbalance Ratio (IR) of 10 and partition the samples
across 10 clients according to a Dirichlet distribution with $\alpha=0.1$. To evaluate robustness under varying degrees of global class imbalance and client heterogeneity, we additionally consider $(\mathrm{IR},\alpha)=(100,0.1)$ and $(10,1.0)$. 
We evaluate annotation budgets corresponding to $20\%$ and $35\%$ of each client's unlabeled pool.

\noindent\textbf{Baselines.}
We compare FedTASC with 8 label-free selection methods grouped into three categories:(1) Random; (2) Feature-space clustering and coverage: KMeans++ \cite{arthur2007kmeanspp}, CoreSet\cite{sener2018coreset}, and Facility Location \cite{wei2015submodularity} select representative samples in the frozen MobileCLIP-S2 \cite{vasu2024mobileclip} feature space.
(3) Cold-start selection methods: ProbCover \cite{yehuda2022probcover}, USL\cite{wang2022usl}, ActiveFT \cite{xie2023activeft}, and Lewis-weight sampling \cite{huang2024lewis}.

\noindent\textbf{Implementation details.}
We adopt MobileCLIP-S2 \cite{vasu2024mobileclip} as the frozen VLM for visual feature extraction and zero-shot pseudo-label generation. For FedTASC, we set $\gamma=0.05$, $\beta=0.25$, and $M=10$, retaining the top 10 prediction scores per class by default. We further vary $\gamma$ and $\beta$ to evaluate the sensitivity of FedTASC to the relative contributions of global class rarity and local specialization. The downstream classifier is a ResNet-18 \cite{he2016resnet} trained with FedAvg \cite{mcmahan2017fedavg} for 100 communication rounds. Every round uses full client participation and 5 local epochs. We conduct each experiment across three different seeds.

\noindent\textbf{Evaluation metrics.}
We report overall top-1 accuracy, macro-F1, tail class accuracy. We additionally evaluate the VLM predictions before and after calibration using pseudo-label accuracy, together with Jensen--Shannon (JS) divergence between the estimated and true global class distributions.

We provide training configurations, dataset details, and additional experimental results in Appendix.

\begin{table*}[t]
    \centering
    \caption{Overall average accuracy (\%) at the $20\%$ and $35\%$ annotation budgets (across 3 seeds).}
    \label{tab:two_seed_baseline_accuracy}
    \setlength{\tabcolsep}{3.5pt}
    \renewcommand{\arraystretch}{1.05}
    \small
    \resizebox{\textwidth}{!}{%
    \begin{tabular}{@{}l*{8}{c}@{}}
        \toprule
        & \multicolumn{2}{c}{CIFAR-10}
        & \multicolumn{2}{c}{CIFAR-100}
        & \multicolumn{2}{c}{FMNIST}
        & \multicolumn{2}{c}{Tiny-ImageNet} \\
        \cmidrule(lr){2-3}\cmidrule(lr){4-5}\cmidrule(lr){6-7}\cmidrule(lr){8-9}
        Method
        & $20\%$ & $35\%$ & $20\%$ & $35\%$
        & $20\%$ & $35\%$ & $20\%$ & $35\%$ \\
        \midrule
        Random & $44.64\!\pm\!1.74$ & $54.87\!\pm\!2.23$ & $21.00\!\pm\!0.29$ & $28.81\!\pm\!0.13$ & $77.41\!\pm\!3.28$ & $82.78\!\pm\!2.23$ & $17.55\!\pm\!0.42$ & $24.92\!\pm\!0.07$ \\
        KMeans++ & $46.51\!\pm\!0.93$ & $59.63\!\pm\!2.13$ & $20.90\!\pm\!1.96$ & $29.13\!\pm\!0.91$ & $80.58\!\pm\!4.16$ & $82.78\!\pm\!4.30$ & $15.85\!\pm\!0.23$ & $23.58\!\pm\!0.19$ \\
        CoreSet & $43.81\!\pm\!1.73$ & $57.52\!\pm\!2.51$ & $16.59\!\pm\!0.37$ & $24.77\!\pm\!0.28$ & $80.25\!\pm\!2.39$ & $83.46\!\pm\!4.03$ & $9.40\!\pm\!0.39$ & $16.63\!\pm\!0.60$ \\
        Facility & $46.65\!\pm\!0.19$ & $57.69\!\pm\!0.02$ & $19.91\!\pm\!0.13$ & $26.91\!\pm\!0.64$ & $79.78\!\pm\!5.09$ & $83.67\!\pm\!4.02$ & $13.94\!\pm\!0.33$ & $19.74\!\pm\!0.11$ \\
        ProbCover & $44.77\!\pm\!2.92$ & $58.37\!\pm\!1.52$ & $18.31\!\pm\!1.22$ & $27.59\!\pm\!0.06$ & $79.35\!\pm\!5.81$ & $83.01\!\pm\!5.74$ & $10.68\!\pm\!0.11$ & $16.34\!\pm\!0.57$ \\
        USL & $47.43\!\pm\!0.06$ & $56.62\!\pm\!4.02$ & $19.82\!\pm\!0.35$ & $27.62\!\pm\!0.55$ & $81.41\!\pm\!3.70$ & $83.65\!\pm\!1.93$ & $15.16\!\pm\!0.06$ & $22.05\!\pm\!1.32$ \\
        ActiveFT & $44.22\!\pm\!0.08$ & $56.16\!\pm\!3.48$ & $21.70\!\pm\!0.08$ & $28.54\!\pm\!0.71$ & $79.70\!\pm\!4.24$ & $82.80\!\pm\!4.88$ & $17.29\!\pm\!0.20$ & $24.52\!\pm\!1.34$ \\
        LewisWeight-Single & $46.68\!\pm\!2.16$ & $57.66\!\pm\!2.96$ & $21.43\!\pm\!0.22$ & $28.55\!\pm\!0.21$ & $80.57\!\pm\!5.42$ & $82.10\!\pm\!3.30$ & $16.67\!\pm\!0.47$ & $24.93\!\pm\!0.10$ \\
        \midrule
        FedTASC & \textbf{$58.71\!\pm\!1.26$} & \textbf{$64.50\!\pm\!4.27$} & \textbf{$21.73\!\pm\!0.28$} & \textbf{$29.28\!\pm\!0.37$} & \textbf{$82.06\!\pm\!2.43$} & \textbf{$86.45\!\pm\!2.35$} & \textbf{$17.97\!\pm\!0.62$} & \textbf{$26.62\!\pm\!0.97$} \\
        \bottomrule
    \end{tabular}%
    }
\end{table*}

\begin{figure*}[t]
    \centering
    \begin{minipage}[t]{0.49\textwidth}
        \centering
        \includegraphics[width=\linewidth]{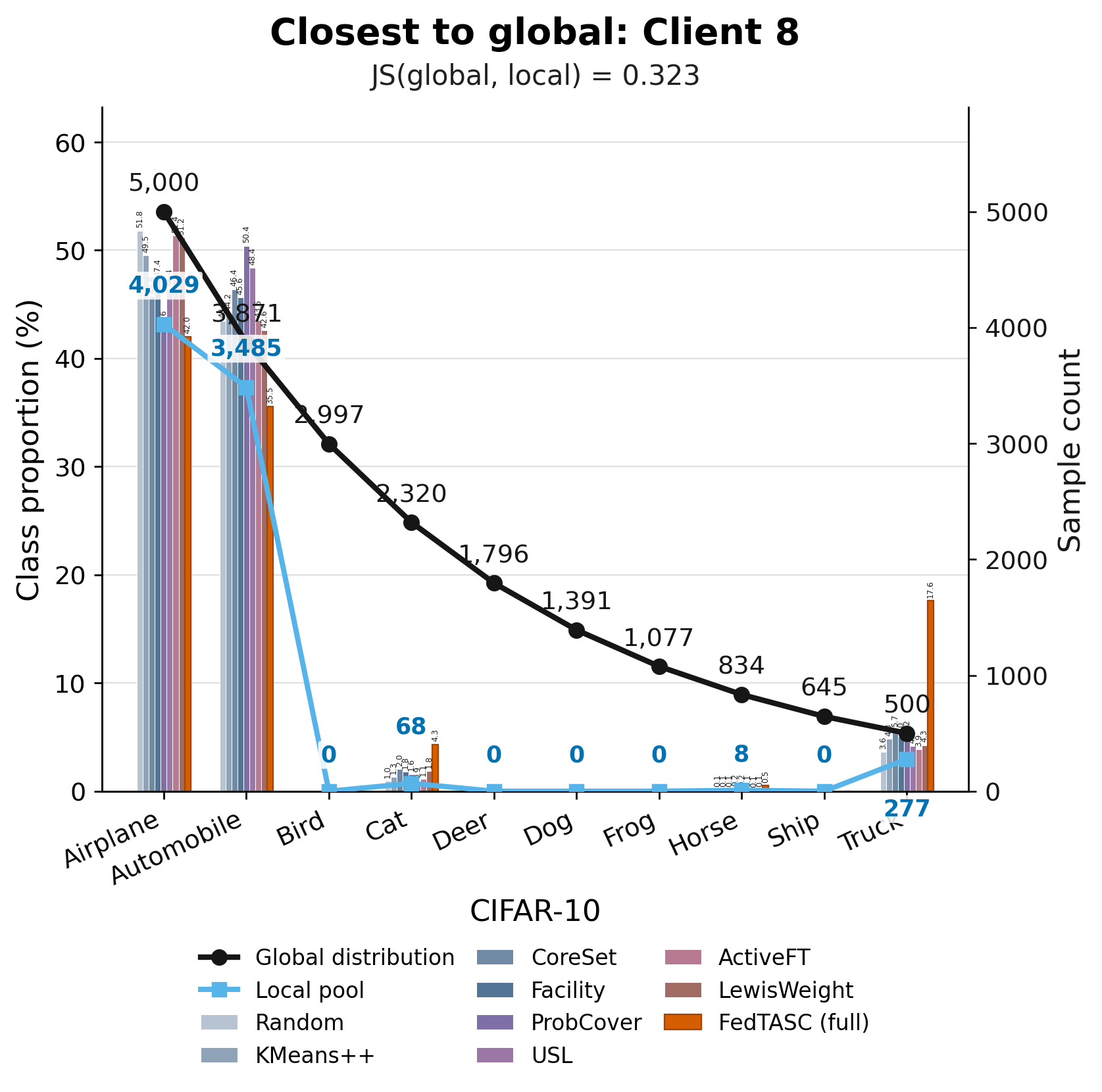}
        {\scriptsize (a)  Client closest to the global distribution\par}
    \end{minipage}%
    \hfill
    \begin{minipage}[t]{0.49\textwidth}
        \centering
        \includegraphics[width=\linewidth]{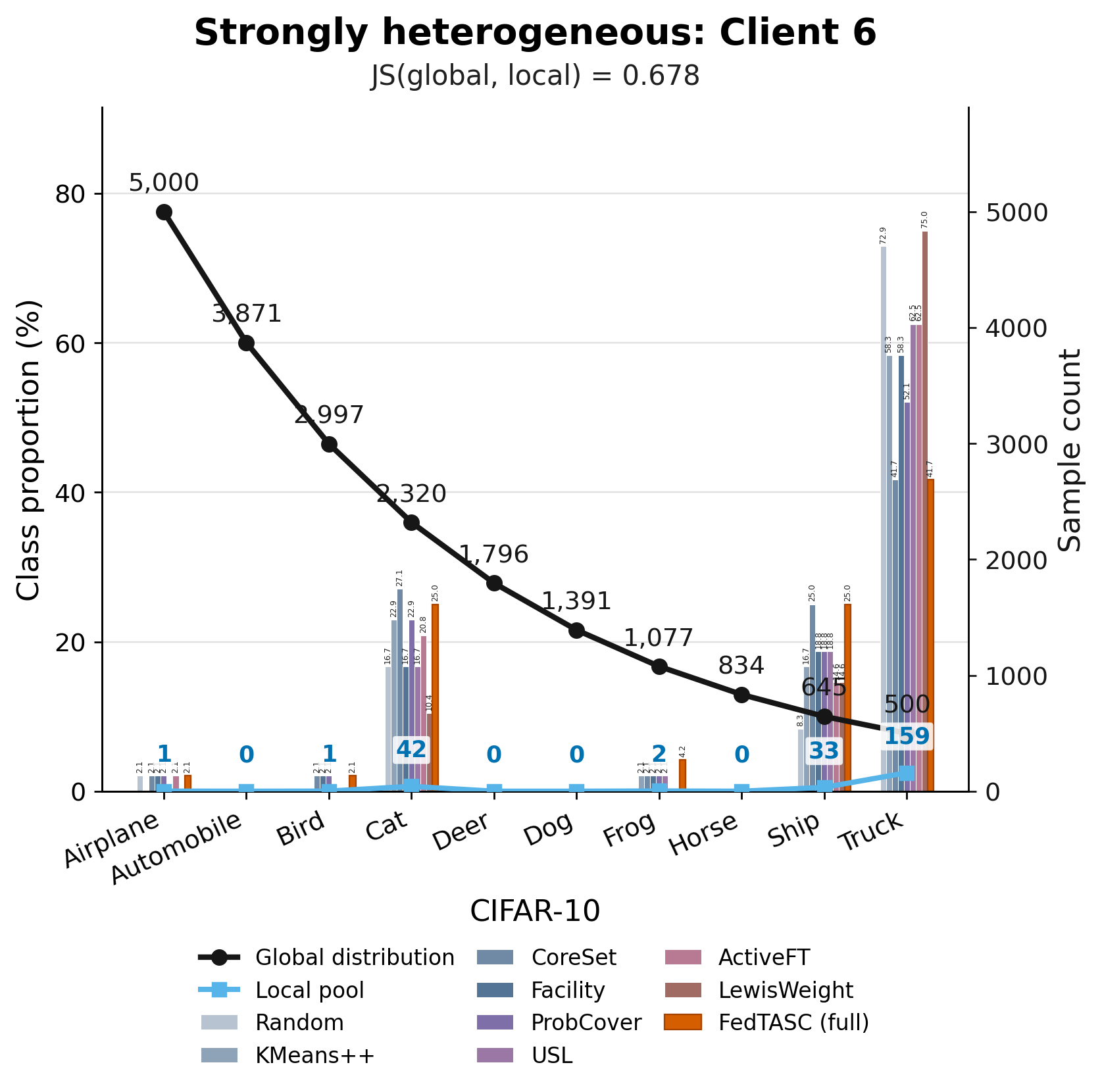}
        {\scriptsize (b) Strongly heterogeneous client\par}
    \end{minipage}
    \caption{One-shot sample selection for two representative CIFAR-10 clients at the $20\%$ annotation budget after Dirichlet partitioning ($\alpha=0.1$): (a) the client closest to the global class distribution and (b) the most heterogeneous client, as measured by JS divergence. Each panel shows the global and local sample counts together with the class proportions selected by the baselines and FedTASC.  }
    \label{fig:cifar10_client_distribution_and_selection}
\end{figure*}

\subsection{Comparison with One-Shot Selection Baselines}
\label{sec:main_results}
\noindent\textbf{Overall accuracy.}
\cref{tab:two_seed_baseline_accuracy} compares FedTASC with eight one-shot baselines across four datasets and two annotation budgets.
FedTASC achieves the highest overall accuracy across all evaluated settings, with particularly notable improvements on CIFAR-10.  
Specifically, it outperforms the strongest baselines by  11.28 and 4.87 percentage points at the 20\% and 35\% budgets, respectively. 
On FMNIST and Tiny-ImageNet, FedTASC also achieves consistent improvements, particularly at the 35\% budget, while its performance on CIFAR-100 remains comparable to the strongest baselines. These results demonstrate the effectiveness of FedTASC for one-shot federated data selection under long-tailed and heterogeneous distributions.

\noindent\textbf{Class-Wise Sample Allocation.}
To further investigate the selection behavior, \cref{fig:cifar10_client_distribution_and_selection} compares the class-wise annotation allocations of different methods for two representative CIFAR-10 clients with distinct local distributions. For the client closest to the global distribution (\cref{fig:cifar10_client_distribution_and_selection} (a)), conventional methods predominantly select samples from locally abundant head classes, whereas FedTASC allocates a larger proportion to globally rare classes such as \textit{truck}. For the highly heterogeneous client (\cref{fig:cifar10_client_distribution_and_selection} (b)), where the globally rare \textit{truck} class dominates the local pool, several baselines concentrate their selections on this single class. In contrast, FedTASC distributes the annotation budget more broadly across locally available classes, including \textit{ship} and \textit{cat}. These observations illustrate how FedTASC jointly exploits global class rarity and local specialization to mitigate selection bias and improve class coverage under heterogeneous data distributions.

\begin{table*}[t]
    \centering
    \caption{Ablation study of FedTASC on CIFAR-10 under varying global IR and client heterogeneity ($\alpha$) at the 20\% annotation budget (averaged over three seeds). Checkmarks indicate enabled components. Acc., F1, and Tail denote overall average accuracy, macro-F1, and tail-class accuracy, respectively. }
    \label{tab:fedtasc_hard_histogram_ablation}
    \scriptsize
    \setlength{\tabcolsep}{3.2pt}
    \renewcommand{\arraystretch}{1.05}
    \begin{tabular}{llcccccccc}
        \toprule
        Dataset / Parameter & Variant
        & \multicolumn{5}{c}{Enabled components}
        & \multicolumn{3}{c}{Performance} \\
        \cmidrule(lr){3-7}\cmidrule(lr){8-10}
        &
        & Global Cal. & Local Cal. & Global Rarity & Local Spec. & KMeans
        & Acc. & F1 & Tail \\
        \midrule
        \multirow{7}{*}{\shortstack[l]{CIFAR-10\\IR=10, $\alpha=0.1$\\$(\gamma,\beta)=(0.05,0.25)$}}
        & FedTASC (full)                  & $\checkmark$ & --           & $\checkmark$ & $\checkmark$ & $\checkmark$ & \textbf{58.71} & \textbf{58.69} & \textbf{48.98} \\
        & Local Calibration               & --           & $\checkmark$ & $\checkmark$ & $\checkmark$ & $\checkmark$ & 56.47 & 56.20 & 47.08 \\
        & w/o Calibration                 & --           & --           & $\checkmark$ & $\checkmark$ & $\checkmark$ & 55.13 & 54.90 & 45.52 \\
        & w/o Global Rarity               & $\checkmark$ & --           & --           & $\checkmark$ & $\checkmark$ & 57.14 & 57.00 & 47.55 \\
        & w/o Local Specialization        & $\checkmark$ & --           & $\checkmark$ & --           & $\checkmark$ & 57.00 & 56.89 & 48.40 \\
        & Local Uniform                    & $\checkmark$ & --           & --           & --           & $\checkmark$ & 55.66 & 55.45 & 45.10 \\
        & Random Within-Group Selection   & $\checkmark$ & --           & $\checkmark$ & $\checkmark$ & --           & 56.56 & 56.19 & 47.58 \\
        \midrule
        \multirow{7}{*}{\shortstack[l]{CIFAR-10\\IR=100, $\alpha=0.1$\\$(\gamma,\beta)=(0.025, 0.05)$}}
        & FedTASC (full)                  & $\checkmark$ & --           & $\checkmark$ & $\checkmark$ & $\checkmark$ & \textbf{44.71} & \textbf{40.93} & \textbf{31.20} \\
        & Local Calibration               & --           & $\checkmark$ & $\checkmark$ & $\checkmark$ & $\checkmark$ & 40.28 & 35.76 & 21.85 \\
        & w/o Calibration                 & --           & --           & $\checkmark$ & $\checkmark$ & $\checkmark$ & 41.38 & 36.22 & 23.98 \\
        & w/o Global Rarity               & $\checkmark$ & --           & --           & $\checkmark$ & $\checkmark$ & 42.52 & 38.09 & 26.08 \\
        & w/o Local Specialization        & $\checkmark$ & --           & $\checkmark$ & --           & $\checkmark$ & 41.17 & 36.27 & 25.35 \\
        & Local Uniform                    & $\checkmark$ & --           & --           & --           & $\checkmark$ & 43.76 & 39.94 & 29.73\\
        & Random Within-Group Selection   & $\checkmark$ & --           & $\checkmark$ & $\checkmark$ & --           & 41.36 & 36.90 & 24.55 \\
        \midrule
        \multirow{7}{*}{\shortstack[l]{CIFAR-10\\IR=10, $\alpha=1$\\$(\gamma,\beta)=(0.05, 0.05)$}}
        & FedTASC (full)                  & $\checkmark$ & --           & $\checkmark$ & $\checkmark$ & $\checkmark$ & \textbf{66.76} & \textbf{66.69} & \textbf{72.73} \\
        & Local Calibration               & --           & $\checkmark$ & $\checkmark$ & $\checkmark$ & $\checkmark$ & 65.79 & 65.93 & 69.83 \\
        & w/o Calibration                 & --           & --           & $\checkmark$ & $\checkmark$ & $\checkmark$ & 66.18 & 66.20 & 71.83 \\
        & w/o Global Rarity               & $\checkmark$ & --           & --           & $\checkmark$ & $\checkmark$ & 64.94 & 64.86 & 71.15 \\
        & w/o Local Specialization        & $\checkmark$ & --           & $\checkmark$ & --           & $\checkmark$ & 66.20 & 66.26 & 72.03 \\
        & Local Uniform                    & $\checkmark$ & --           & --           & --           & $\checkmark$ & 65.02 & 65.06 & 70.93 \\
        & Random Within-Group Selection   & $\checkmark$ & --           & $\checkmark$ & $\checkmark$ & --           & 66.37 & 66.34 & 71.95 \\
        \bottomrule
    \end{tabular}
\end{table*}

\begin{figure*}[t]
    \centering
    \includegraphics[width=\textwidth]{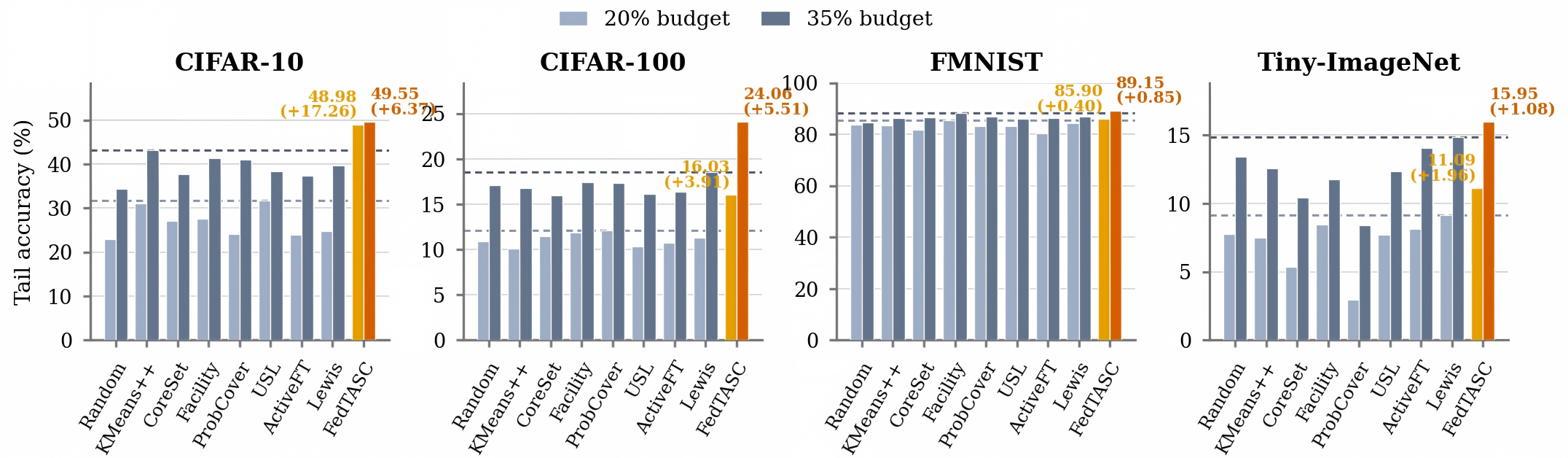}
    \caption{Tail-class accuracy on four datasets under two annotation budgets.}
    \label{fig:tail_accuracy_four_datasets}
\end{figure*}

\noindent\textbf{Tail-Class Recognition.}
\cref{fig:tail_accuracy_four_datasets} further compares the tail-class accuracy across four datasets. FedTASC consistently achieves the highest tail-class accuracy under both annotation budgets. Notably, it improves tail-class accuracy over the strongest baselines by 17.26 and 6.37 percentage points on CIFAR-10, and by 3.91 and 5.51 points on CIFAR-100, under the 20\% and 35\% budgets, respectively. Improvements are also observed on FMNIST and Tiny-ImageNet. Together with the overall accuracy results in \cref{tab:two_seed_baseline_accuracy}, these findings demonstrate that FedTASC effectively enhances tail-class recognition while maintaining competitive overall classification performance.

Additional t-SNE visualizations of the selected samples are provided in Appendix.

\subsection{Ablation Studies}
\label{sec:ablation}

\noindent\textbf{Component Ablation under Varying Data Distributions.}
\cref{tab:fedtasc_hard_histogram_ablation} evaluates the contributions of individual FedTASC components on CIFAR-10 under different degrees of global class imbalance and client heterogeneity.
FedTASC consistently achieves the best overall accuracy,
macro-F1, and tail-class accuracy across all three settings.
Removing global calibration degrades performance, particularly
under severe long-tail imbalance ($\mathrm{IR}=100$), where
tail-class accuracy drops from 31.20\% to 23.98\%.
Replacing global calibration with local calibration further
reduces tail accuracy to 21.85\%, highlighting the limitations
of relying solely on highly skewed local data.

Removing either global rarity or local specialization also
degrades performance, with tail-class accuracy decreasing
by 5.12 and 5.85 percentage points, respectively, at
$\mathrm{IR}=100$. Moreover, replacing K-means with random
within-group selection or adopting local uniform budget
allocation reduces performance, confirming the complementary
benefits of tail-aware allocation and representative sampling.
Comparing different data distributions, increasing IR from
10 to 100 degrades tail-class accuracy, while reducing client
heterogeneity ($\alpha=1$) improves performance. Nevertheless,
FedTASC consistently outperforms its variants, demonstrating
the effectiveness of its components across different
imbalance and heterogeneity levels.

\noindent\textbf{Effectiveness of Global VLM Calibration.}
To further examine VLM calibration under domain shift,
we conduct additional experiments on EuroSAT, a
domain-specific satellite image dataset \cite{helber2019eurosat}. \cref{tab:eurosat_calibration_quality}
compares global calibration with local calibration and
uncalibrated VLM predictions. 
Global calibration achieves
the highest pseudo-label accuracy (33.54\%) and the lowest
JS divergence (0.1409) between the
estimated and true global class distributions, compared
with 30.36\% and 0.2595 without calibration.
These results demonstrate that aggregating class-wise
confidence statistics across clients can mitigate VLM
prediction biases and improve global distribution estimation.

\begin{figure}[H]
    \centering
    \includegraphics[width=0.49\columnwidth]{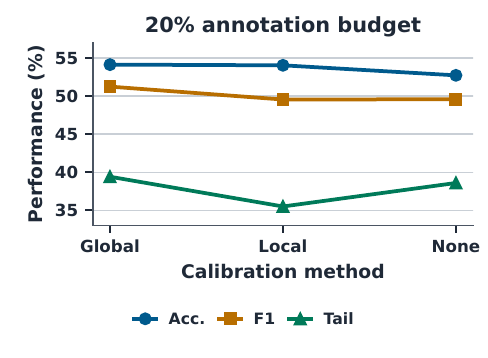}
    \hfill
    \includegraphics[width=0.49\columnwidth]{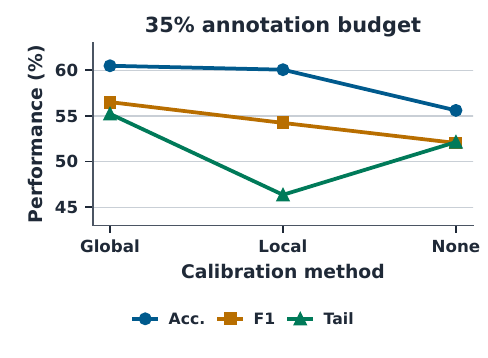}
    \caption{Classification performance on EuroSAT under
    (a) 20\% and (b) 35\% annotation budgets.}
    \label{fig:eurosat_budget_comparison}
\end{figure}

\cref{fig:eurosat_budget_comparison} further evaluates
the downstream classification performance under 20\%
and 35\% annotation budgets. Global calibration consistently
achieves the best overall accuracy, macro-F1, and tail-class
accuracy. Notably, local calibration can even underperform
uncalibrated predictions on tail classes, highlighting the
limitations of client-specific calibration under heterogeneous
data distributions. These findings support the importance
of leveraging global contextual knowledge for reliable
VLM-assisted sample selection.

\begin{table}[H]
    \centering
    \caption{Calibration comparison on EuroSAT. JS compares the global true class distribution with the pseudo-label distribution. Lower JS divergence is better.}
    \label{tab:eurosat_calibration_quality}
    \scriptsize
    \setlength{\tabcolsep}{2.2pt}
    \renewcommand{\arraystretch}{1.05}
    \resizebox{\columnwidth}{!}{%
    \begin{tabular}{lcc}
        \toprule
        Method
        & Pseudo-label Acc. (\%) $\uparrow$
        & JS $\downarrow$ \\
        \midrule
        Global Calibration (FedTASC)
        & \textbf{33.54} & \textbf{0.1409} \\
        Local Calibration
        & 31.40 & 0.1759 \\
        w/o Calibration
        & 30.36 & 0.2595 \\
        \bottomrule
    \end{tabular}
    }
\end{table}

\subsection{Parameter Sensitivity Analysis}

The coefficients $\gamma$ and $\beta$ control global class rarity and local specialization, respectively. As shown in \cref{tab:parameter_sensitivity_cifar}, increasing $\gamma$ from 0.05 to 0.25 while fixing $\beta=0.25$ reduces both overall and tail accuracy on CIFAR-10 and CIFAR-100, suggesting that excessive rarity weighting may compromise representative sample
coverage. In contrast, increasing $\beta$ from 0.25 to 0.50 while fixing $\gamma=0.05$ improves tail accuracy by 2.62 and 0.21 percentage points on CIFAR-10 and CIFAR-100, respectively, at the cost of lower overall accuracy. The setting $(\gamma,\beta)=(0.10,0.50)$ further improves tail accuracy on CIFAR-100 to 17.55\%, but reduces both overall and tail accuracy on CIFAR-10 relative to the default setting. Overall, the default setting $(\gamma,\beta)=(0.05,0.25)$ achieves the highest overall accuracy on both datasets, while a larger $\beta$ can provide additional tail-class benefits.

\begin{table}[t]
    \centering
    \caption{Parameter sensitivity on CIFAR-10 and
    CIFAR-100. We report overall accuracy, macro-F1,
    and tail-class accuracy (\%).}
    \label{tab:parameter_sensitivity_cifar}
    \scriptsize
    \setlength{\tabcolsep}{3pt}
    \renewcommand{\arraystretch}{1.05}
    \resizebox{\columnwidth}{!}{%
    \begin{tabular}{@{}lccccc@{}}
        \toprule
        Dataset & $\gamma$ & $\beta$
        & Accuracy (\%) & F1 (\%) & Tail accuracy (\%) \\
        \midrule
        CIFAR-10
        & 0.05 & 0.25 & \textbf{58.71} & \textbf{58.69} & 48.98 \\
        & 0.25 & 0.25 & 55.05 & 54.93 & 46.73 \\
        & 0.05 & 0.50 & 56.07 & 56.17 & \textbf{51.60} \\
        & 0.10 & 0.50 & 55.97 & 55.90 & 48.25 \\
        \midrule
        CIFAR-100
        & 0.05 & 0.25 & \textbf{21.73} & 20.94 & 17.24 \\
        & 0.25 & 0.25 & 20.04 & 19.23 & 16.58 \\
        & 0.05 & 0.50 & 21.07 & 20.26 & 17.45 \\
        & 0.10 & 0.50 & 21.34 & 19.92 & \textbf{17.55} \\
        \bottomrule
    \end{tabular}%
    }
\end{table}

\section{Conclusion}
In this paper, we proposed FedTASC, a VLM-assisted one-shot FALframework for cold-start learning under global long-tailed class distributions and local client heterogeneity. FedTASC leverages global confidence statistics to mitigate VLM prediction biases and improve pseudo-label-based distribution estimation. By jointly considering global class rarity and local class specialization, it enables tail-aware annotation budget allocation and representative sample selection without initial labeled data. Extensive experiments  demonstrate that FedTASC improves overall classification performance and tail-class recognition compared with existing active learning strategies. Ablation studies further validate the benefits of the proposed scheme.

\section*{LLM Usage Statement}

We used ChatGPT (OpenAI) to assist with editing and refining author-produced text, code, experimental analyses, figures, and research descriptions. Its use included English language polishing, improving the clarity of manuscript descriptions, and assisting with the presentation and visualization of experimental results. The authors reviewed and verified the AI-assisted content and take full responsibility for the accuracy and integrity of the manuscript.

\clearpage


\end{document}